\documentclass[11pt]{article}

\usepackage{microtype} 
\usepackage{booktabs}  
\usepackage{url}       
\usepackage{graphicx}  
\graphicspath{{../img/}{img/}} 
\usepackage{amsmath}
\usepackage{amsthm}

\usepackage[preprint]{automl}

\makeatletter
\renewcommand{\c@nferencestring}{Preprint.}
\makeatother

\usepackage{natbib}
\title{Within-Epoch Augmentation Schedules as a Search Space}

\author[1]{\nameemail{Usha Shrestha}{ushaqshrestha@gmail.com}}
\author[1]{\nameemail{Radu Timofte}{radu.timofte@uni-wuerzburg.de}}
\author[1]{\nameemail{Dmitry Ignatov}{dmytro.ignatov@uni-wuerzburg.de}}

\affil[1]{Computer Vision Lab, CAIDAS \& IFI, University of W\"urzburg, Germany}

\hypersetup{%
  pdfauthor={Usha Shrestha, Radu Timofte, Dmitry Ignatov},
  pdftitle={Batch-Level Augmentation Schedules as a Search Space},
  pdfsubject={Automated machine learning; data augmentation; schedule search},
  pdfkeywords={data augmentation, augmentation schedule, batch-level augmentation, mixup, CutMix, search space, TPE, large language models}
}

\begin{document}

\maketitle

\begin{abstract}
Data augmentation, which manufactures extra training examples by transforming existing ones, appears in nearly every image-classification pipeline. These methods are almost always applied as a stationary policy, one method at one strength held constant throughout training. Where the time axis has been touched for this family it has been through rules that vary one method at a time, mostly fixed by hand in advance. To our knowledge the within-epoch composition and order of these methods has not been treated as a space to search, and no corpus of evaluated schedules exists on which search algorithms can be compared. We ask whether the arrangement of that augmentation, which methods apply at which strengths in which order, changes accuracy enough to repay searching for a good one. We define a schedule as an ordered list of segments and evaluate 571 of them on Imagenette with ResNet-18. Augmentation itself matters in both directions: 94.6 percent of the schedules beat an unaugmented reference, while the worst falls 14 points below it. Arrangement appears to pay on top of that. The best composed schedule exceeds the strongest single-method policy we tested, the cheap alternative, by 1.8 points, a margin that also carries the strength tuning and the deeper search behind it. Reordering a schedule's segments, holding its methods, strengths and fractions fixed, changes accuracy by 1.9 points on average in single-seed runs, which this design cannot yet separate from seed noise. In a single run of each, Tree-structured Parzen Estimator (TPE) search reaches 0.8456 against the 0.8310 random search returns on the same budget of 100 evaluations, and stays first when the winners are re-evaluated at three seeds. An LLM fine-tuned on accuracy-ordered pairs shows no reliable benefit over the same model prompted few-shot at 1.9 times the candidate budget: its best schedule is 0.18 points higher, its mean 0.06 lower, and the two are within noise of each other on re-evaluation. 
\end{abstract}

\section{Introduction}

Batch-level augmentation is close to universal in modern image classification. Methods such as mixup \citep{zhang2018mixup} and CutMix \citep{yun2019cutmix}, which combine two images and their labels, and Cutout \citep{devries2017cutout} and GridMask \citep{chen2020gridmask}, which delete regions and leave the label alone, act on a batch after it has been assembled on the GPU. They cost little to add and usually help a model generalize, which is why they are used so widely.

Almost all of them are applied as a stationary policy: one method, one strength, held constant for every batch of every epoch. The time axis has been examined for other families, and the results do not point one way. Curriculum learning \citep{bengio2009curriculum} established that the order in which a network sees material changes the model it produces. Population Based Augmentation \citep{ho2019pba} varies the choice of per-image operations over the course of training and beats a fixed policy. RandAugment \citep{cubuk2019randaugmentpracticalautomateddata} tried constant, random, linearly increasing, and rising-bound schedules for its global magnitude, found no difference on CIFAR-10, and kept the constant one. Whether scheduling pays therefore depends on what is being scheduled. Where batch-level augmentation has been varied over training at all, it has been varied one method at a time, usually by a rule fixed in advance \citep{yu2021mwh, liu2023overtraining, choi2024colorfulcutout} and in one case by feedback from the model itself \citep{yang2024adaaugment}. To our knowledge the within-epoch composition and order of these methods has not been treated as a space to search.

Searching that space requires something the field does not have. Architecture search became tractable once NAS-Bench-101 \citep{ying2019nasbench101} and NAS-Bench-201 \citep{dong2020nasbench201} published tables of evaluated candidates, which let competing algorithms be compared without anyone retraining a network. Augmentation search has no equivalent, and a strict analogue is out of reach here, because strengths and fractions are continuous and a proposed schedule will almost never coincide with a labeled one. The difficulty also starts one step earlier, since there is no agreed definition of what a single candidate is. What this paper supplies is that definition together with a pool of labels on which competing algorithms can be run against the same measurements. Any claim about arrangement has to rest on a definition supplied first.

This paper asks one question: does the arrangement of batch-level augmentation inside training, meaning which methods apply at which strengths in which order, change final accuracy enough to repay the cost of searching for a good arrangement? Two questions follow from it. The first is what the arrangement has to beat, since the obvious cheap alternative is to pick one good method and run it unchanged for the whole epoch. The second is which search strategy recovers a good arrangement for the fewest training runs.

We answer both by making a schedule an object and then searching over it. A schedule is an ordered list of segments, each naming a method, a strength, and the share of each training epoch that segment occupies, together with a validator that draws the boundary between a valid candidate and an invalid one. That definition is enough for a training loop to execute a candidate and for any search algorithm to propose one, which is what makes a matched comparison possible. We evaluate several hundred schedules under a single frozen training protocol and compare four ways of choosing what to evaluate next: random sampling, model-based search, an LLM prompted with worked examples, and the same LLM fine-tuned on pairs of schedules ordered by measured accuracy. A separate ablation holds a schedule's methods, strengths, and fractions fixed and changes only their order, which isolates the one variable this definition commits to and a set-valued definition would not. And because a composed schedule should have to earn its complexity, we also run the strongest single-method policies the corpus contains, each applied unchanged across the whole epoch, as the baseline every searched schedule has to beat.

Two earlier papers in this line searched a different space, the per-sample transformation pipeline, where a candidate is torchvision code rather than a schedule \citep{shrestha2026bruteforce, shrestha2026semantic}. The LLM arm here reuses their performance-guided fine-tuning loop, together with its base model, adapter configuration and sampling settings. What it operates on is new: the candidate, the validator, the executor, the dataset, and the training budget all differ, as do the random, TPE and permutation arms, the single-method baselines, and the corpus itself.

Between 92 and 97 percent of the schedules each search arm evaluated beat a no-augmentation reference, and 94.6 percent of the 571 do, while the worst falls about 14 points below it, so the choice is consequential in both directions. Picking one good method and running it unchanged recovers most of that gain but not all of it: the strongest single-method policy sits 1.8 points below the best searched schedule. In this study model-based search spent a fixed budget best, reaching a better schedule than random search found, in half the evaluations, with finely resolved strengths rather than the round values the other arms returned. Fine-tuning the LLM on accuracy-ordered pairs shows no reliable benefit over prompting the same model few-shot, even with 1.9 times the candidate budget. Re-evaluating each arm's winner at three new seeds reorders the middle of this ranking while leaving its ends in place, and three seeds cannot separate the leading arms statistically.

\section{Related Work}
\label{sec:related}

\subsection{Batch-level augmentation}

The batch-level family splits on one question: whether the operation changes the label. Mixup \citep{zhang2018mixup} blends two images pixel by pixel, $\tilde{x} = \lambda x_i + (1-\lambda) x_j$, and blends their one-hot labels by the same $\lambda$, which is drawn from a $\mathrm{Beta}(\alpha, \alpha)$ distribution. Training on the region between labeled points rather than only on the points themselves smooths the decision boundary, reduces memorization of noisy labels, and improves calibration \citep{thulasidasan2019calibration}. CutMix \citep{yun2019cutmix} keeps the label blending and replaces the see-through blend with a pasted rectangle, setting $\lambda$ to the pixel fraction each source contributes, so the network keeps seeing sharp features of both classes. ResizeMix \citep{qin2020resizemix} shrinks the whole source image before pasting, which guarantees the pasted region contains the object instead of an empty corner. SaliencyMix \citep{uddin2021saliencymix} and PuzzleMix \citep{kim2020puzzlemix} add a saliency step to the same end. Every method in this group changes the loss to a weighted sum over two labels, $\lambda L(f(\tilde{x}), y_a) + (1-\lambda) L(f(\tilde{x}), y_b)$.

The second group removes part of an image and leaves its label untouched. Cutout \citep{devries2017cutout} zeroes a square region. Random Erasing \citep{zhong2020erasing} fills the hole with noise instead. GridMask \citep{chen2020gridmask} deletes a regular grid of small squares so the damage is spread out and the object is never fully hidden, and Hide-and-Seek \citep{singh2017hideandseek} drops grid cells at random. Their loss is ordinary cross-entropy even though the goal matches the mixing group, which is to stop the network relying on one small giveaway patch.

More augmentation is not automatically better. \citet{balestriero2022classdependent} show that the same policy helps some classes and hurts others, and \citet{Aboudeshish2025augmentation} report mixup and CutMix lowering accuracy on a gesture-recognition model where random cropping helped. Which methods to use and how strongly has no fixed answer, which is what makes it a search problem \citep{shorten2019survey, yang2023survey}.

\subsection{Scheduling the augmentation}

Almost all of the methods above are applied as a stationary policy, meaning one setting held constant for the entire run. The exceptions are informative and few. Population Based Augmentation \citep{ho2019pba} learns a policy that changes over training and shows those learned schedules transfer to other models, which is direct evidence that timing affects the result independently of the choice of operation. Adversarial AutoAugment \citep{zhang2020advautoaugment} generates its policy online so the policy drifts as training proceeds, although the paper does not frame it as a schedule. RandAugment \citep{cubuk2019randaugmentpracticalautomateddata} tested constant, random, linearly increasing, and rising-bound schedules for its global magnitude and found no accuracy difference, then kept the constant one.

Within the batch-level family itself the exceptions are single-method rules fixed before training. Mixup Without Hesitation \citep{yu2021mwh} runs mixup for the early part of training and plain augmentation afterwards, matching the accuracy of a mixup run twice as long. \citet{liu2023overtraining} show that switching mixup off partway through avoids a generalization loss that appears when it runs to the end, and locate the switch by hand. Colorful Cutout \citep{choi2024colorfulcutout} raises the difficulty of its erasure on a curriculum as training proceeds, and reports that without the curriculum the method performs like plain Cutout. AdaAugment \citep{yang2024adaaugment} is the one that reads back from the model, setting per-sample strength from the target network's current performance rather than from a trajectory. In each case the trajectory is fixed by hand before training, derived online for one method at a time, or learned by a single algorithm for a single model. What none of this provides is the schedule itself as the object being searched, specified tightly enough that competing algorithms can be run in the same space and compared on the same labels. Population Based Augmentation learns one schedule with one algorithm and stops there. The space defined in Section~\ref{sec:space} is our attempt to fill that gap for the batch-level family.

\subsection{Searching a policy space}

Random search is a stronger baseline in low-dimensional spaces than its simplicity suggests \citep{bergstra2012random}. Tree-Structured Parzen Estimator (TPE) \citep{bergstra2011tpe} models the densities of good and bad configurations separately and proposes candidates that maximize their ratio. Optuna \citep{akiba2019optuna} implements TPE behind a define-by-run interface, where the search space is described by the sampling code that executes during a trial rather than fixed in advance, which suits variable-length objects like schedules. For comparison, the automated augmentation line that starts with AutoAugment \citep{cubuk2019autoaugmentlearningaugmentationpolicies} and continues through RandAugment and TrivialAugment \citep{muller2021trivialaugment} searches a fixed menu of per-image operations and says nothing about when during training they apply.

\subsection{LLMs as search method}

A separate line uses a language model as the component of a search algorithm that proposes the next candidate. OPRO \citep{yang2024opro} shows the model a list of past solutions sorted by score and asks for a better one. FunSearch \citep{romeraparedes2024funsearch} pairs a program-writing LLM with an automatic checker and finds new results in combinatorics. EvoPrompting \citep{chen2023evoprompting} runs an evolutionary loop over generated architectures, Eureka \citep{ma2023eureka} evolves reward functions scored by reinforcement-learning outcomes, and AlphaEvolve \citep{novikov2025alphaevolve} scales the idea to frontier models. Nearly all of these keep the model frozen and adapt through the prompt or through selection between runs. For augmentation specifically, \citet{duru2026adaptive} pair a frozen LLM with accuracy feedback and modify policies through the prompt across training cycles, and broader surveys cover LLM-based augmentation mostly for text \citep{ding2024dataaugmentationusinglarge}.

We update LLM weights instead. Given two schedules with measured accuracies, the better one becomes the training target and the worse one goes into the prompt, so the model trains on the mapping from a weaker configuration to a stronger one. This is supervised imitation of configurations that measured better, and it needs no reward model, no ranking loss, and no policy-gradient loop, which avoids the overoptimization failure that reward-model pipelines have to manage \citep{gao2023rewardhacking}. Instruction tuning in this style improves behavior on tasks the model was not tuned on \citep{longpre2023flancollectiondesigningdata, ouyang2022traininglanguagemodelsfollow}, at the known risk of eroding general ability when pushed hard on one narrow objective \citep{luo2025forgetting}. LoRA \citep{hu2021loralowrankadaptationlarge} and the 4-bit variant in QLoRA \citep{dettmers2023qlora} are what let a 7-billion-parameter model, its adapters, and its optimizer state share one 24\,GB card.

\section{The Schedule Space}
\label{sec:space}

\begin{figure}[tb]
    \centering
    \includegraphics[width=0.98\linewidth]{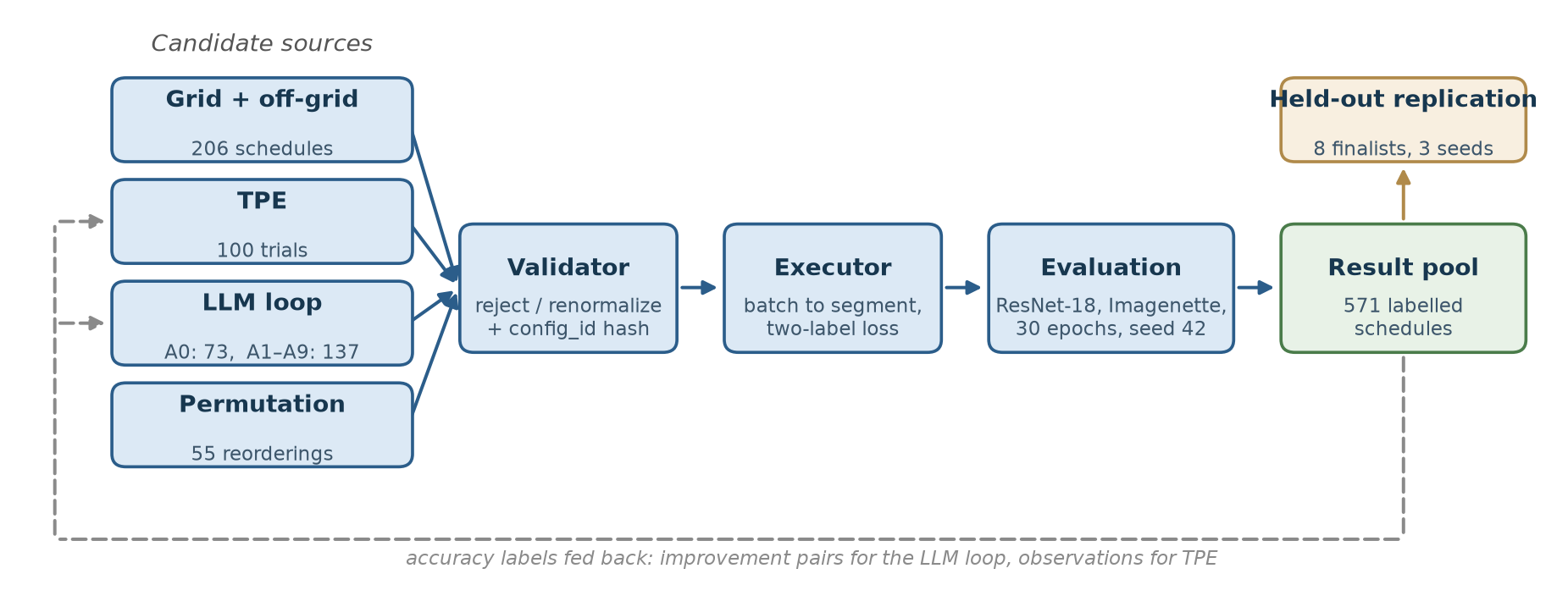}
    \caption{The path from candidate to label, shared by every arm. The four sources on the left differ only in how they choose what to propose next; everything downstream of the validator is identical, which is what makes the arms comparable. The dashed return path carries measured accuracy back to the two adaptive arms, and the eight finalists are re-evaluated once more under the second protocol of Section~\ref{sec:setup}.}
    \label{fig:pipeline}
\end{figure}

Figure~\ref{fig:pipeline} gives the whole pipeline before we describe its parts. Every candidate passes the same validator, the same executor, and the same 30-epoch evaluation, and lands in one shared result pool. Two search methods read that pool back: TPE as observations for its surrogate, and the LLM loop as improvement pairs to fine-tune on. 

Comparing search algorithms requires a definition of a candidate that does three things: a training loop must execute it, any search algorithm must propose it, and any two algorithms must recognize when they have proposed the same one. The batch-level literature offers no such definition, because each method is normally used on its own and at one setting, so there has been nothing to compare. We therefore define one. All eight methods come from existing work; the grammar, the validator, the executor, and the corpus are this paper's own.

\begin{figure}[tb]
    \centering
    \includegraphics[width=1.0\linewidth]{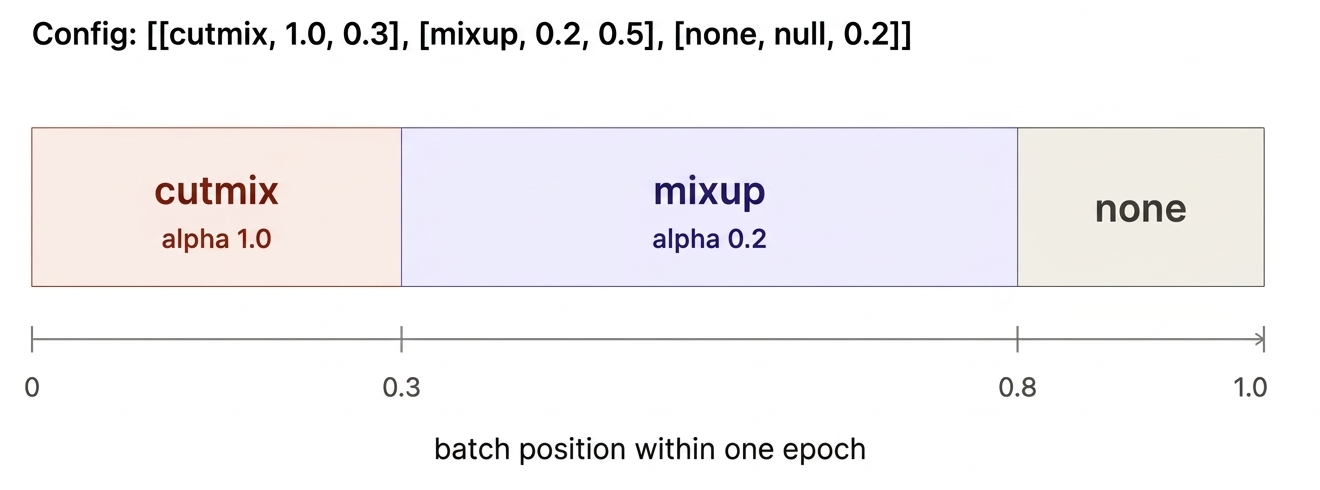}
    \caption{A schedule with three segments: CutMix for the first 30\,\% of each epoch, then mixup for the next 50\,\%, then no augmentation for the last 20\,\%.}
    \label{fig:schedule}
\end{figure}

A schedule is a JSON list of segments. Each segment names a method, a strength $\alpha$, and the fraction of each training epoch the segment occupies. Segments apply in the order written, and their fractions must sum to exactly 1.0, so a schedule covers the whole epoch with no gaps and no overlap. Schedules hold at most four segments. Figure~\ref{fig:schedule} shows one.

We define eight methods, each with a fixed strength range and a fixed meaning for $\alpha$ (Table~\ref{tab:methods}). Fixing the range per method is what makes the comparison matched, since every method then searches an identically bounded space. Any size-related parameter is expressed as a fraction of the image size rather than in pixels, so a schedule means the same thing at any resolution. We include the \texttt{none} method deliberately: a schedule consisting of one \texttt{none} segment is the no-augmentation reference, and shorter \texttt{none} segments let a search buy rest inside an otherwise augmented epoch.

\begin{table}[tb]
    \centering
    \small
    \begin{tabular}{l l l}
        \toprule
        \textbf{Method} & \boldmath$\alpha$ \textbf{range} & \textbf{Meaning of} \boldmath$\alpha$ \\
        \midrule
        none            & \mbox{--}        & null, no augmentation \\
        \midrule
        \multicolumn{3}{l}{\emph{Label-mixing: loss carries two labels and a weight}} \\
        mixup           & \mbox{0.1--1.0}  & $\mathrm{Beta}(\alpha,\alpha)$ mixing coefficient \\
        cutmix          & \mbox{0.1--2.0}  & $\mathrm{Beta}(\alpha,\alpha)$ mixing coefficient \\
        resizemix       & \mbox{0.1--0.8}  & min.\ resize scale of pasted source \\
        \midrule
        \multicolumn{3}{l}{\emph{Input-corruption: label unchanged, ordinary cross-entropy}} \\
        cutout          & \mbox{0.05--0.5} & hole size as fraction of image side \\
        erasing         & \mbox{0.05--0.5} & patch size as fraction of side, noise fill \\
        gridmask        & \mbox{0.3--0.7}  & kept ratio per grid unit (higher is milder) \\
        hide and seek   & \mbox{0.05--0.5} & per-cell drop probability on a $4\times4$ grid \\
        \bottomrule
    \end{tabular}
    \caption{The eight schedule methods, their strength ranges, and the meaning of the strength parameter. The two groups differ in whether the method rewrites the label, which decides the loss the executor builds.}
    \label{tab:methods}
\end{table}

A single validator enforces the grammar under one of two policies. The \emph{renormalize} policy, used for search methods that propose nearly valid schedules, clips out-of-range strengths, drops non-positive fractions, and rescales the remainder to sum to exactly 1.0, with the last segment absorbing any rounding difference. The \emph{reject} policy, used to check LLM output and for sanity checks, raises an error on any violation instead of fixing it. We hash a validated schedule with MD5 over its canonical JSON and truncate the digest to 12 characters, giving a \texttt{config\_id} that names and deduplicates it across every method.

Two generators populate the space before any search runs. The grid generator builds ordered sequences of one to four segments, shuffles them with a fixed seed, and crosses them with a grid of strengths and epoch splits. The off-grid generator draws a random number of segments up to four, samples strengths anywhere in the validator's range, and assigns random fractions, which gives surrogate models and LLMs examples between the grid points rather than only on them. A third generator, used only for the order ablation in Section~\ref{sec:order}, re-emits an existing schedule's segments in new orders and changes nothing else.

\section{Executing a Schedule}
\label{sec:exec}

The executor receives each training batch together with its index and the total number of batches in the epoch. It computes progress as $(\textit{batch} + 0.5)/\textit{total}$ and assigns the batch to the segment whose cumulative window contains that point. Using the midpoint rather than the edge keeps the assignment balanced and guarantees the last batch lands in the last segment.

For label-mixing methods the executor returns the mixed images, both label vectors, and the mixing weight $\lambda$. For paste-style methods $\lambda$ is the exact pixel ratio; for mixup it is drawn from the Beta distribution. It may be a single value for the batch or one value per image, and the loss handles both. For input-corruption methods the executor returns the corrupted images with $\lambda = 1$ and both labels set to the same vector, so the loss reduces to standard cross-entropy.

Training ResNet-18 under this executor needs one change, to the loss. It is cross-entropy with \texttt{reduction='none'}, which lets the training loop form $\lambda \cdot \mathrm{CE}(o, y_a) + (1-\lambda) \cdot \mathrm{CE}(o, y_b)$ itself and average over the batch. When $\lambda = 1$ and $y_b = y_a$ the result is bit-identical to standard cross-entropy, so the unaugmented path is unchanged by the addition. The executor validates the schedule once before training starts, so an invalid configuration fails before it consumes GPU time. Augmentation applies only to training batches, and test accuracy is always measured on clean images, so no schedule can gain by corrupting the test set.

\begin{figure}[tb]
    \centering
    \includegraphics[width=0.96\linewidth]{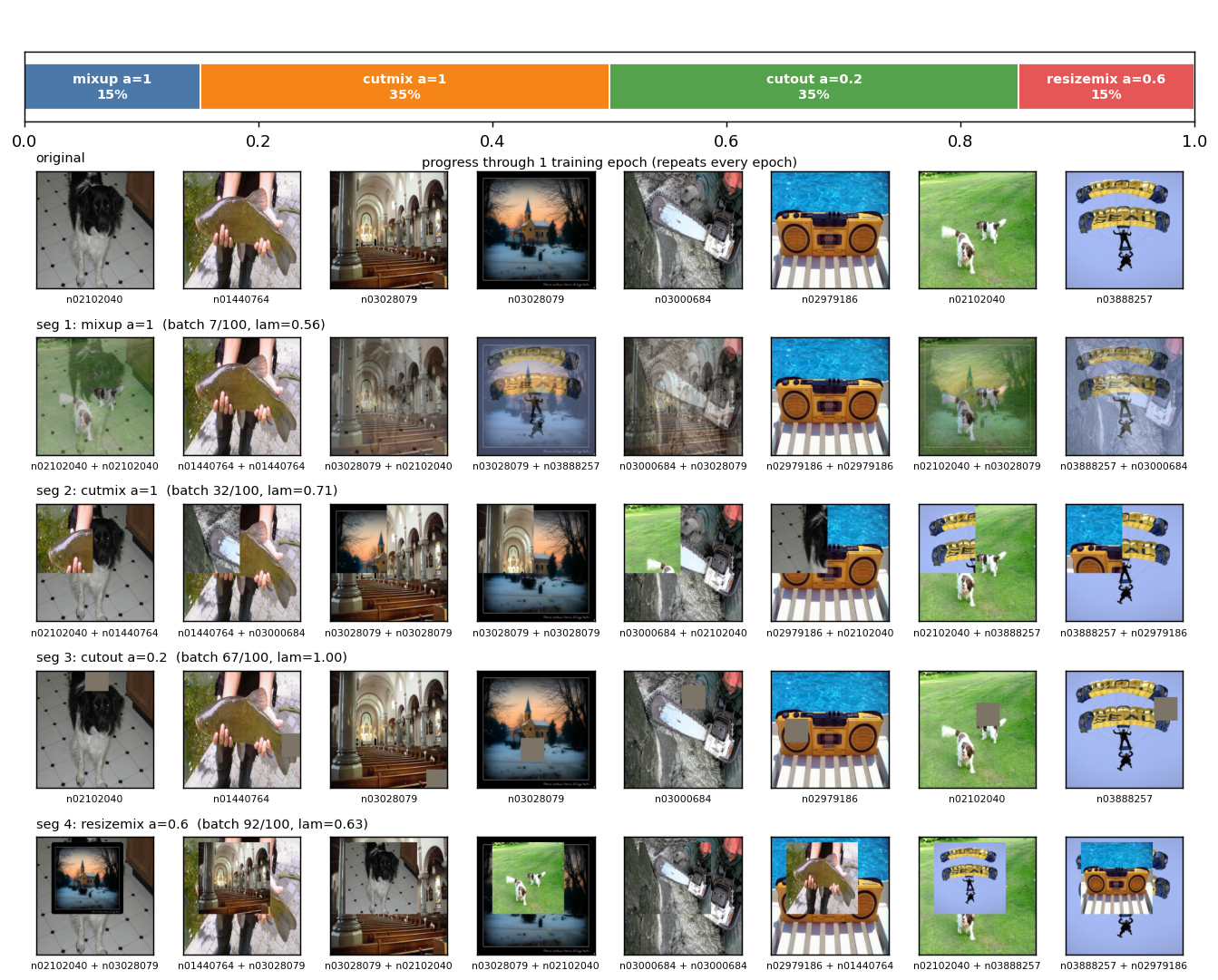}
    \caption{A four-segment schedule executing across one epoch. The bar at the top gives the segment layout. The first row of images is the unaugmented batch; each row below it is a batch drawn from one segment in turn, with the resulting label pair printed underneath each image.}
    \label{fig:epoch}
\end{figure}

A segment's fraction is a share of the batches within one epoch, and the schedule repeats identically in every epoch rather than splitting the run into an early phase and a late phase. The schedule \texttt{[["cutmix", $\alpha$, 0.4], ["cutout", $\alpha$, 0.6]]} applies CutMix to the first 40\,\% of each epoch's batches and Cutout to the remaining 60\,\%, in all 30 epochs. Because the data loader reshuffles every epoch, the images landing in a given segment change each time, so over a full run the schedule behaves close to a fixed mixture of its methods with a fixed within-epoch order. This space cannot express a curriculum across the run, such as mild augmentation early and strong augmentation late. What it can express, and what Section~\ref{sec:order} tests, is the order of methods inside the epoch. Figure~\ref{fig:epoch} shows a four-segment schedule executing on real Imagenette batches.

\section{Search Strategies}
\label{sec:search}

\subsection{Random search} 
Random sampling is the reference the adaptive arms have to beat, and it is a demanding one: in spaces of this dimension it is competitive with more elaborate strategies \citep{bergstra2012random}, and it carries no modeling assumption that could be wrong. The seeded grid and the off-grid sampler together contribute its 206 schedules. This arm does not adapt at all.

\subsection{TPE}
\label{sec:tpe}
Random sampling treats every trial as independent and cannot use what earlier trials revealed. We chose TPE \citep{bergstra2011tpe} through Optuna \citep{akiba2019optuna} because a schedule is a variable-length object whose later dimensions depend on earlier ones, which most Bayesian optimizers cannot express but a define-by-run interface can. For each slot, the sampler proposes a method, a strength inside that method's range, and a raw weight; the validator converts the weights into fractions summing to 1.0 under the renormalize policy. Optuna stores the study in an SQLite database, and when a proposed configuration's hash already has a stored result, the method reuses that label instead of retraining. We ran 100 trials at 30 epochs each.

The methods do not have equal budgets, and two of this paper's conclusions turn on the number of candidates each evaluated. Random search contributes 206 evaluated schedules, TPE 100, few-shot prompting 73, and the fine-tuned loop 137. Random search is largest because it doubles as the seed pool the LLM arm trains on. TPE reaches a better schedule than random search on half its evaluations (Section~\ref{sec:arms}), so a larger random budget works against the method that wins. The fine-tuned loop had 1.9 times the candidates of the few-shot control of Section~\ref{sec:ft}. The asymmetry favors the fine-tuned arm, which is the arm that scores lower on re-evaluation, so it cannot explain that result away; it does, however, disadvantage few-shot prompting. Both LLM arms also draw on labels the random arm produced, the fine-tuned loop for training and few-shot prompting for its worked examples, so neither figure is the full cost of running them.

\subsection{LLM search loop} 
The generator is OlympicCoder-7B \citep{olympiccoder7b}, a code model chosen because a schedule is serialized as JSON and the task is closer to structured code completion than to prose. We reuse the performance-guided fine-tuning loop from the transformation-pipeline work \citep{shrestha2026bruteforce} as a new mode, changing the candidate from Python code to a JSON schedule. The loop pools candidates from the evaluated results and deduplicates them on configuration, seed, and fidelity. The prompt builder forms worse-to-better pairs over schedules serialized as compact JSON: the prompt carries the weaker schedule and its accuracy, and the training target is the stronger one wrapped in \texttt{<sched>} tags. Extraction tolerates the tag misspellings the model produces and falls back to a fenced JSON block.

Every generated schedule passes through the validator under the reject policy. On failure, the loop feeds the error message back into the prompt and the model retries once; a second failure marks the candidate invalid. The loop then deduplicates survivors by \texttt{config\_id} against both the evaluated pool and the current batch and writes them into one evaluation-ready configuration file per cycle.

Cycle A0 uses the base model with few-shot prompting and no fine-tuning, which makes it the control for the fine-tuned cycles that follow. We ran it for 100 generations, of which 73 survived deduplication and validation. Cycles A1 through A9 then ran 20 generations each, 180 in total, of which 137 survived. From A1 onward the model is fine-tuned on improvement pairs drawn from the pool before generating the next batch, and every valid schedule's accuracy folds back into that pool, so the model sees progressively more labeled examples. The fine-tuned arm therefore had 1.9 times as many evaluated candidates as its own control, which is the budget asymmetry Section~\ref{sec:ft} reads the comparison against. LoRA adapters use rank 32 and scaling factor $\alpha = 32$ with dropout 0.05, attached to the attention and feed-forward projections across layers 0 to 23. Training uses a paged 8-bit AdamW optimizer at a learning rate of $1.5\times10^{-4}$ under a cosine schedule, an effective batch size of 8, and three optimizer epochs per cycle. The base model loads in 4-bit NF4 precision. Generation uses temperature 0.8, top-$k$ 70, and top-$p$ 0.9.

\subsection{Order permutation}
\label{sec:perm}

This method holds a source schedule's methods, strengths, and fractions fixed and re-emits its segments in a new order. It does not permute the whole corpus, since it needs sources worth permuting and a spread across quality. It keeps only schedules with at least two segments, then ranks the eligible schedules by accuracy, splits them into three equal tiers, and takes the five highest-scoring schedules from each tier. Stratifying rather than taking a global top-$k$ is deliberate. The strongest schedules in this corpus cluster around a few compositions, so a plain top-$k$ would confound the size of the order effect with that clustering and with selection bias. Sampling across tiers also leaves room for a question a top-$k$ cannot ask: whether order matters more for weak schedules than for strong ones. The generator drops the identity order. A two-segment source has exactly one alternative, a three-segment source has five, and a four-segment source has 23, so the generator draws a fixed random sample of five. Every reordering is re-validated under the reject policy, re-hashed, and dropped on collision with anything already evaluated. That yielded 55 reorderings across 15 sources.

\subsection{Single-method baselines}
\label{sec:singlegen}

A schedule is only worth composing if it buys something over the obvious alternative, which is picking one good method and running it for the whole epoch. The corpus already contains 45 such single-segment schedules, so we need no new generator. To compare them against the best schedule each search method found, we ranked the 45 by accuracy and took the top five, which use only two distinct methods: resizemix three times and cutmix twice. We therefore kept the strongest setting of each, resizemix at $\alpha = 0.2$ and cutmix at $\alpha = 2.0$, and re-ran both under the second protocol.

\section{Experimental Setup}
\label{sec:setup}

Comparing search strategies works only if every candidate is trained the same way, so that a difference in accuracy is attributable to the schedule and not to the setup. Every evaluation reported here therefore runs under one frozen protocol, and between two evaluations only the schedule changes.

We train a ResNet-18 \citep{7780459} on Imagenette \citep{howard2019imagenette}, the ten-class subset of ImageNet \citep{deng2009imagenet}. Each evaluation runs for 30 epochs at seed 42, optimized with stochastic gradient descent at an initial learning rate of 0.01 and momentum 0.9, batch size 64, dropout 0.2, and a cosine-annealing learning-rate schedule. Before training, fixed preprocessing resizes every image to $256\times256$, converts it to a tensor, and normalizes it; the schedule then acts on the assembled batch. 

A second protocol serves the replication of Section~\ref{sec:seeds}. Those runs train on a random 90\,\% of Imagenette's training split and are scored on its validation split, which this paper reports as the test set throughout and which holds 3925 images, so a single image is worth 0.025 accuracy points; the held-back 10\,\% is not used. Two things therefore differ from the first protocol: the training set is a random 90\,\% subset rather than the whole split, and the runs use seeds 23, 42, and 59 rather than 42 alone. Everything else is held at the values above. The schedules re-evaluated there were selected on test accuracy under the first protocol, so the replication re-scores an already-selected winner rather than providing an unbiased estimate of it. The two protocols are not directly comparable, so Section~\ref{sec:seeds} reports a schedule's accuracy under both.

Comparisons between arms use rank-based tests throughout, because the accuracy distributions are skewed and the arms differ in size by a factor of three: Kruskal--Wallis across the four arms, pairwise Mann--Whitney $U$ with Holm correction and Cliff's $\delta$ as the effect size, and the Friedman test, with the Wilcoxon signed-rank test as its post-hoc, for the seed-blocked replication. Budget-matched comparisons resample $m$ schedules without replacement from an arm's pool, 6000 times, and report the mean and the 2.5th and 97.5th percentiles of the resulting best-of-$m$ distribution.

The corpus totals 571 evaluated schedules: 206 from random search, 100 from TPE, 210 from the LLM arm (73 few-shot and 137 fine-tuned), and 55 from the order permutation arm. All runs executed inside the NN-GPT ecosystem \citep{ABrain.NNGPT, ABrain.LEMUR2} on NVIDIA RTX 3090 or 4090 cards with 24\,GB of memory. The validator, the generators, and all 571 labeled schedules are released at \url{https://github.com/ABrain-One/nn-gpt/tree/main/ab/gpt/brute/trans/augment/gen_result}, so the comparisons reported here can be re-derived without retraining anything. 

\section{Results}
\label{sec:results}

\subsection{Most schedules beat no augmentation, and a few are far worse}

The corpus holds 571 schedules, each trained for 30 epochs under the protocol of Section~\ref{sec:setup}. Training the same network with no augmentation at all reaches 0.7949, and that single run is the reference every schedule is measured against.

Across the four search arms, 92 to 97 percent of schedules scored above the reference, with arm means between 0.8117 and 0.8176; every one of the 55 order permutations cleared it, putting the whole corpus at 94.6 percent. The failures are not small: the worst random-search schedule drops to 0.7493, the worst from the fine-tuned LLM to 0.7134, and one TPE trial sinks to 0.6548, which is 14.0 points below the reference. Bad schedules are rare in this corpus but expensive when they occur, and the worst costs more than the best gains. We read that as the practical case for searching the space rather than choosing a configuration by intuition. 

\subsection{Model-based search finds the best schedule on half the budget, in a single run}
\label{sec:arms}

TPE reaches the best schedule any search arm found, on a smaller budget, and random search reaches the worst of the four on the largest. Table~\ref{tab:arms} lays out the search methods, counting the LLM's few-shot and fine-tuned cycles separately. TPE's best schedule scores 0.8456 and its mean 0.8176 over 100 trials; random search evaluated twice as many schedules and reached 0.8318, with the lowest mean at 0.8117.

\begin{table}[tb]
    \centering
    \small
    \begin{tabular}{l r l c c}
        \toprule
        \textbf{Search method} & \textbf{n} & \textbf{Mean [95\,\% CI]} & \textbf{Best} & \textbf{Beats base} \\
        \midrule
        No augmentation       & 1   & --                       & 0.7949 & -- \\
        Random search         & 206 & 0.8117 [.8101, .8132]    & 0.8318 & 92\,\% \\
        TPE                   & 100 & 0.8176 [.8124, .8228]    & \textbf{0.8456} & 92\,\% \\
        LLM, few-shot (A0)    & 73  & 0.8158 [.8135, .8181]    & 0.8364 & 97\,\% \\
        LLM, fine-tuned (A1--A9) & 137 & 0.8152 [.8127, .8177] & 0.8382 & 96\,\% \\
        \bottomrule
    \end{tabular}
    \caption{TPE reaches the best schedule on 100 evaluations while random search reaches a worse one on 206. The LLM row splits into few-shot generation and fine-tuned generation. The confidence interval is on the mean; ``Beats base'' is the share of an arm's schedules above the no-augmentation reference. The table covers the 516 schedules proposed by a search method; the 55 order permutations of Section~\ref{sec:order}, which include the highest single accuracy in the study at 0.8512, are not a search arm and are excluded.}
    \label{tab:arms}
\end{table}

The confidence intervals show how little separates the search methods on the average schedule. TPE's interval overlaps both LLM intervals, so those three cannot be told apart by their means, and random search is lowest, its interval stopping just short of the few-shot arm's. What matters in practice is the best schedule, since a practitioner keeps it and discards the rest.

\begin{figure}[tb]
    \centering
    \includegraphics[width=\linewidth]{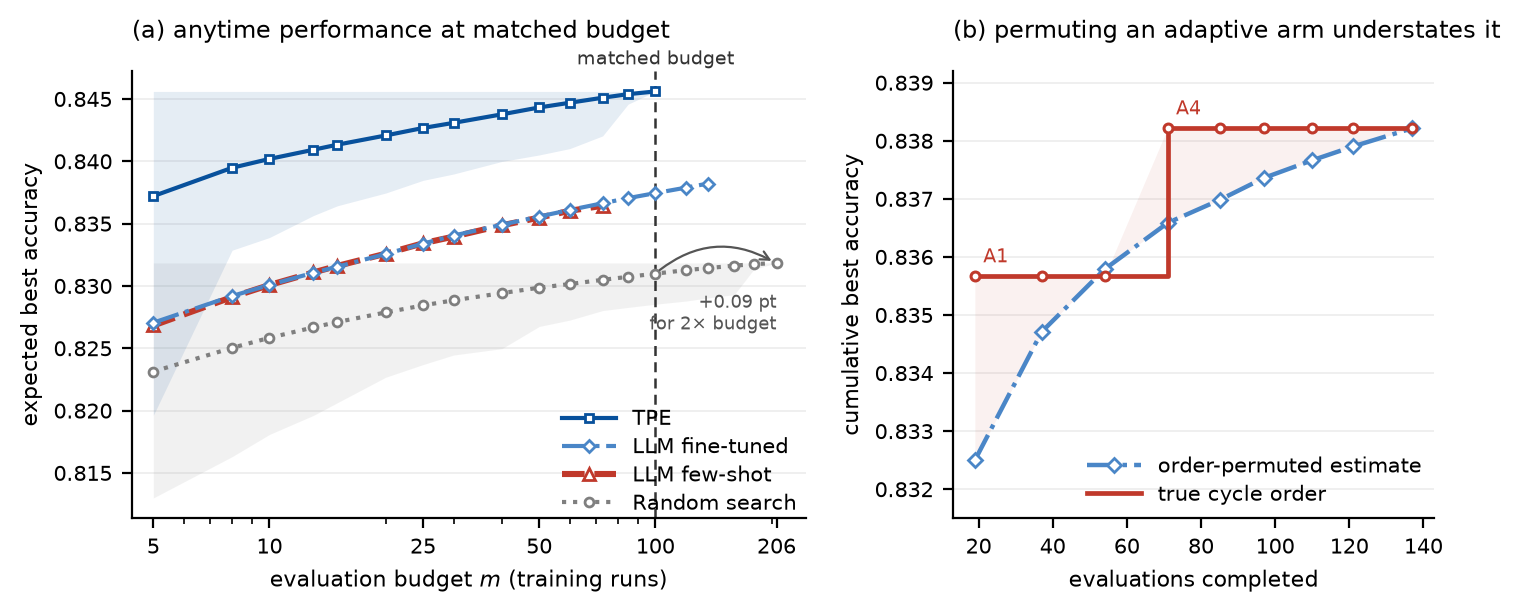}
    \caption{(a) Expected best accuracy from resampling $m$ schedules without replacement from each arm's pool, 6000 times per point; bands are 95\,\% ranges, drawn for the two arms that carry the budget comparison. The comparison we rely on is at $m = 100$, where TPE's pool is used whole: random search returns 0.8310 against TPE's 0.8456, and random search has saturated, its last 106 evaluations being worth 0.088 points. Because resampling discards proposal order, the curves below $m = 100$ describe each pool rather than the search that produced it, and Optuna's first ten trials are random draws in any case. (b) The direction of that error is arm-specific. The fine-tuned generator, the one adaptive arm whose cycle order is recorded, exceeds its own resampled estimate at most budgets, the resampled curve running above it between roughly 50 and 71 evaluations; an arm that improved steadily would be flattered instead.}
    \label{fig:anytime}
\end{figure}

Random search evaluated 206 schedules against TPE's 100, and best-of-$n$ rises with $n$, so the comparison as stated favors random search. We therefore re-derive it at equal budget. Resampling $m$ schedules without replacement from an arm's pool, 6000 times, gives the best schedule that pool would be expected to yield on a budget of $m$ draws (Figure~\ref{fig:anytime}a). Cut to TPE's 100 evaluations, random search returns 0.8310 on average, with a 95\,\% range of [0.8285, 0.8318], against TPE's 0.8456. Matching the budget widens TPE's margin over random search from 1.38 points to 1.46, because random search has already saturated: its last 106 evaluations move its expected best by 0.088 points.

That comparison is exact only at $m = 100$, where every TPE label is used and no resampling of its pool is involved. Below that budget the curve is not an anytime curve. Resampling discards the order in which a candidate was proposed, and for an adaptive arm the direction of the resulting error depends on where in the sequence its good trials fell. An arm that improved steadily is flattered at small $m$, because its late good trials get pulled into small budgets. The fine-tuned generator is understated instead. Its best candidate arrived in the fourth of nine cycles, roughly halfway through its evaluations, so its true trajectory runs above its own resampled estimate at most budgets, dipping below only between about 50 and 71 (Figure~\ref{fig:anytime}b). For TPE the direction is unknown, because the trial order was not retained. The study database that Section~\ref{sec:tpe} describes was overwritten after the search finished, and the copy we hold records two trials rather than the hundred, while the per-trial result files carry no trial index. Optuna also draws its first ten trials at random before the surrogate takes over, so the plotted TPE values below roughly ten evaluations are not model-based search at all. We therefore rest the budget-matched claim on $m = 100$ and read the rest of the curve as descriptive only.

\begin{figure}[tb]
    \centering
    \includegraphics[width=1.0\linewidth]{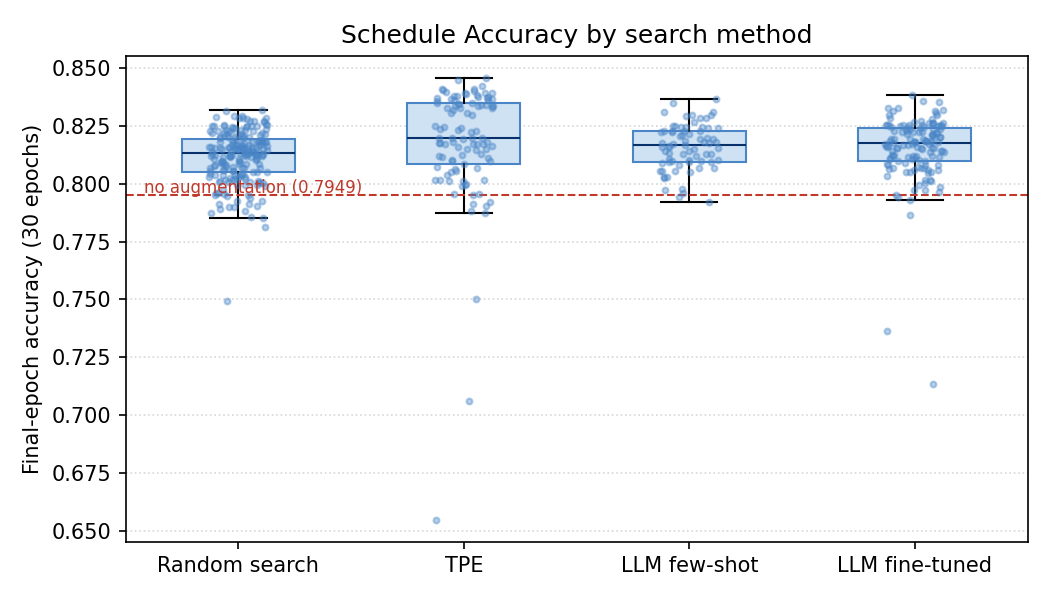}
    \caption{TPE reaches the highest schedules and the widest spread; random search is the lowest, and the two LLM arms sit between them. The three non-TPE arms have almost identical interquartile ranges, 0.0135 to 0.0145, against TPE's 0.0264. Almost every schedule in every arm clears the no-augmentation reference, and the arms are told apart most clearly by their upper tail, though the rank tests of Section~\ref{sec:ranks} also separate random search over the whole distribution. Boxes span the interquartile range, points are individual schedules, and the dashed line is the no-augmentation reference at 0.7949.}
    \label{fig:bymethod}
\end{figure}

Figure~\ref{fig:bymethod} shows the distributions behind the table. TPE has the highest median and the widest spread, producing both the highest schedules of any search arm and the lowest outliers. Random search is low, with a median of 0.8132, and the two LLM arms sit in a narrow band just above it at 0.8163 and 0.8176. Their interquartile ranges are indistinguishable from random search's, so the spread separates TPE from the rest rather than ranking the other three. One interpretation of TPE's spread is that a model-based sampler concentrates trials where its surrogate predicts well, reaching corners of the space random sampling never visits and so meeting the bad corners along with the good.

Table~\ref{tab:best} lists the winning schedule from each arm. The three strongest all open with a label-mixing segment and close with a short corruption segment. TPE's winner is the only one whose strengths are finely resolved: resizemix at 0.79 and mixup at 0.76, values that fall between the points the random arm visited rather than on round numbers. The LLM arms emit round strengths instead. Two of the four in the fine-tuned winner, resizemix at 0.80 and cutout at 0.30, happen not to appear among the random arm's draws, but they are round values a coarser grid would include. The random arm is not purely a grid: 450 of its 529 strength values, 85 percent, fall on a 0.05 spacing, and the off-grid sampler of Section~\ref{sec:space} supplies the remaining 15 percent, spread over 32 of its 206 schedules. A coarse grid therefore accounts for most of that arm's coverage but not all of it. None of TPE's 100 trials reused a stored label; every \texttt{config\_id} in the corpus is distinct. This suggests TPE's margin comes from resolving strengths more finely than a grid of that spacing does. A finer grid would of course reach those values, at the price of multiplying evaluations across every other dimension as well.

\begin{table}[tb]
    \centering
    \small
    \begin{tabular}{l l c}
        \toprule
        \textbf{Method} & \textbf{Best schedule} & \textbf{Accuracy} \\
        \midrule
        Random search   & gridmask 0.40 (0.67), cutout 0.35 (0.33) & 0.8318 \\
        TPE             & resizemix 0.79 (0.35), mixup 0.76 (0.50), cutout 0.27 (0.15) & \textbf{0.8456} \\
        LLM, few-shot   & mixup 0.50 (0.40), resizemix 0.60 (0.40), cutout 0.30 (0.20) & 0.8364 \\
        LLM, fine-tuned & mixup 0.50 (0.20), cutmix 2.0 (0.30), resizemix 0.80 (0.30), cutout 0.30 (0.20) & 0.8382 \\
        \bottomrule
    \end{tabular}
    \caption{The three best schedules all open with a label-mixing segment and close with a short corruption segment. Only TPE's winner uses finely resolved strengths; the LLM arms emit round values. Each segment is written as method, strength, and epoch-fraction in parentheses.}
    \label{tab:best}
\end{table}

Label-mixing methods own the top of the space without owning its average. Every one of the ten best schedules in the corpus contains at least one mixing segment; all ten come from TPE and the order permutations, and resizemix in particular opens most of the strongest TPE schedules. That pattern lines up with the single-method ranking, where the two strongest standalone policies are resizemix and cutmix, both label-mixing methods, and no corruption-only method reaches either. However, averaged over the whole pool, schedules using any mixing method score 0.8141, level with the 0.8154 of schedules built only from input-corruption methods.

\subsection{Rank tests separate random search, but not the other three arms}
\label{sec:ranks}

\begin{figure}[tb]
    \centering
    \includegraphics[width=\linewidth]{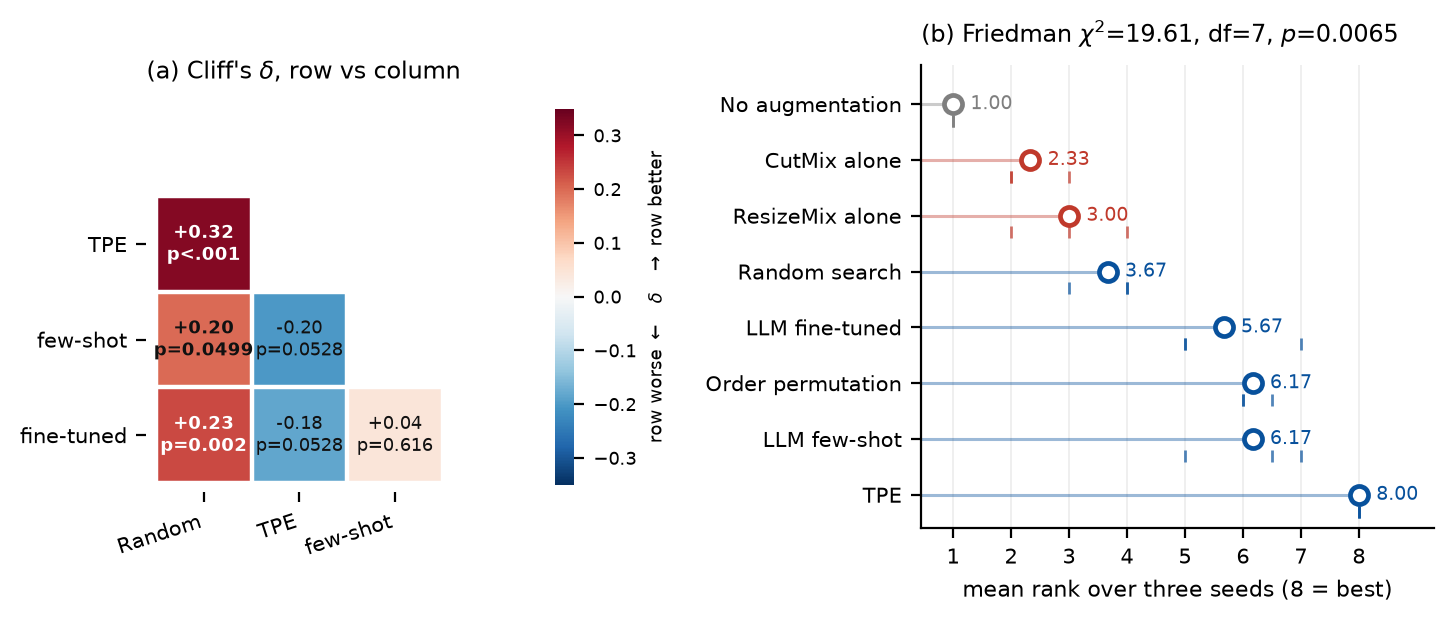}
    \caption{(a) Pairwise Cliff's $\delta$ over the 516 search labels with Holm-corrected Mann--Whitney $p$ values; outlined cells are significant at $\alpha = 0.05$. Random search falls below all three other arms and the remaining three do not separate. (b) Mean rank over the three re-evaluation seeds of Section~\ref{sec:seeds}, with ticks marking the rank at each individual seed. The Friedman test rejects equality, but the two-sided Wilcoxon signed-rank test cannot fall below $p = 0.25$ at three blocks, whatever the data, so no pairwise post-hoc test is possible.}
    \label{fig:ranks}
\end{figure}

Arm means say little when the distributions are skewed and the sample sizes differ by a factor of three, so we also compare the arms by rank. A Kruskal--Wallis test over all 516 search labels rejects the hypothesis that the four arms draw from one distribution ($H = 28.52$, $\mathrm{df} = 3$, $p = 2.8 \times 10^{-6}$, $\eta^{2}_{H} = 0.050$). Pairwise Mann--Whitney $U$ tests with Holm correction (Figure~\ref{fig:ranks}a) place random search below all three of the others, with Cliff's $\delta$ between $-0.20$ and $-0.32$. The other three do not separate: TPE sits at $p = 0.053$ against each LLM arm, and the two LLM arms are indistinguishable ($p = 0.616$, $\delta = +0.04$ for fine-tuned against few-shot, the direction Figure~\ref{fig:ranks}a plots). Two of these sit either side of $\alpha$ by a hair, random search against few-shot prompting at $p = 0.0499$ and TPE against each LLM arm at $p = 0.0528$, so the line between separated and not is arbitrary here. All of it rests on trials drawn from one run of each arm, which Section~\ref{sec:limits} returns to. The rank test therefore sharpens the one claim the confidence intervals left loose, that random search is the weakest arm, and leaves the top of the ranking where Table~\ref{tab:arms} left it.

We use unpaired tests here rather than the Friedman test because the corpus has no block structure: each schedule is evaluated once, by one arm, so there is nothing to pair across arms. Friedman does apply to the replication of Section~\ref{sec:seeds}, where eight methods are measured at the same three seeds, and it rejects equality there ($\chi^{2} = 19.61$, $\mathrm{df} = 7$, $p = 0.0065$ under the $\chi^{2}$ approximation). Its mean ranks reproduce the order of the means, with one tie, between the permutation winner and few-shot prompting (Figure~\ref{fig:ranks}b). No post-hoc test can follow it. At three blocks the two-sided Wilcoxon signed-rank test has only eight distinct sign patterns and so a smallest attainable $p$ of 0.25, whatever the data, so the pairwise question is closed by the design rather than by the evidence. For the same reason we draw no critical-difference diagram, which is defined over average ranks across several datasets and is not available from one.

\subsection{Fine-tuning shows no reliable benefit over few-shot prompting}
\label{sec:ft}

Fine-tuning did not pay for itself here, but the evidence is mixed. The fine-tuned cycles produced 137 evaluated schedules against few-shot prompting's 73, yet they average 0.8152 against the few-shot 0.8158, so the mean moved 0.06 points the wrong way. The best fine-tuned schedule reaches 0.8382 against the few-shot best of 0.8364, a gain of 0.18 points, or seven images of the 3925-image test set. That is less than the amount most finalists move between seeds (Section~\ref{sec:seeds}), though not less than the fine-tuned finalist's own 0.15-point spread. The extra budget does not explain that gain away. Taken in its true cycle order, the fine-tuned arm had already reached 0.8382 after 71 evaluations, marginally fewer than few-shot prompting's 73, so the 0.18 points are not bought with its extra candidates. What the loop cannot show is a benefit that survives re-evaluation.

\begin{figure}[tb]
    \centering
    \includegraphics[width=1.0\linewidth]{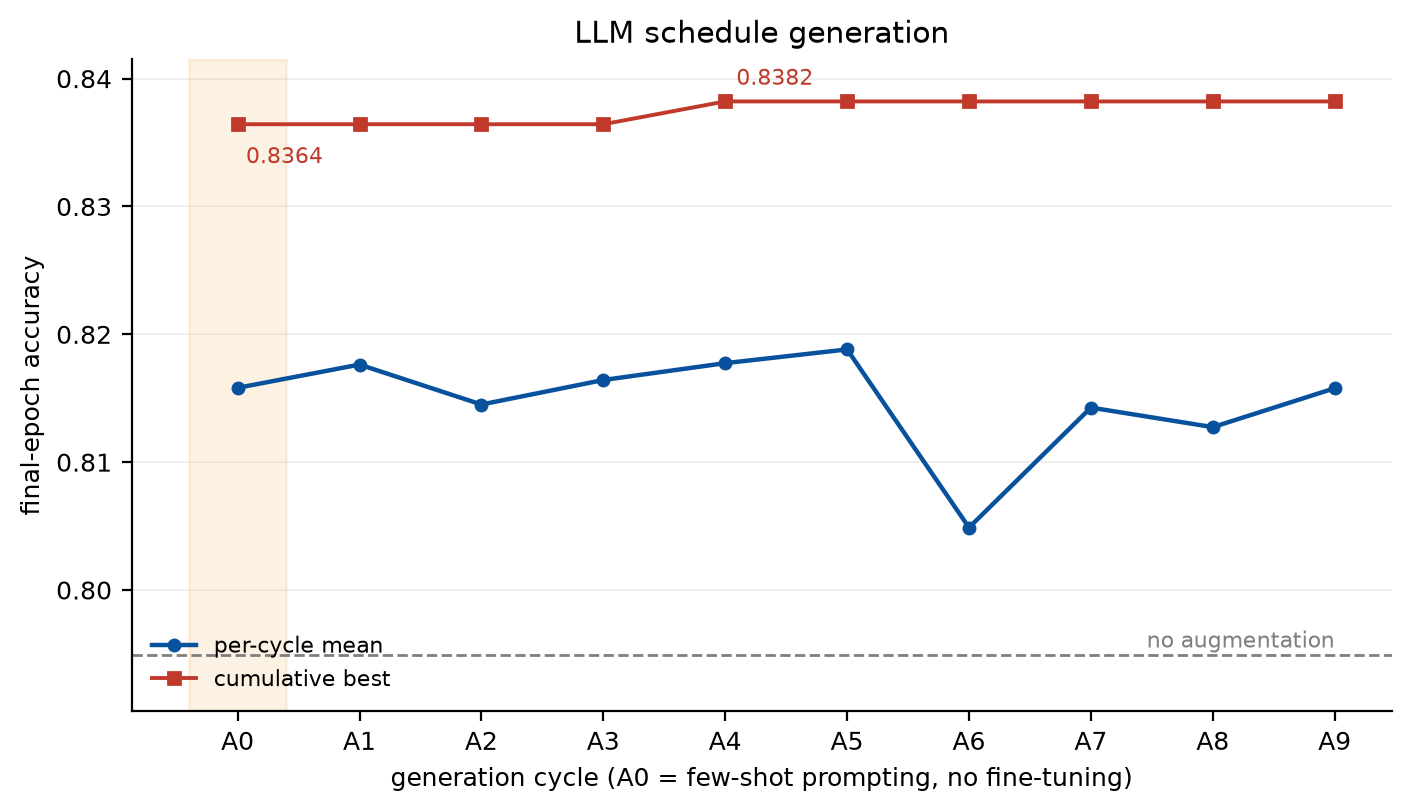}
    \caption{Nine cycles of fine-tuning move the cumulative best once, at A4, and leave the per-cycle mean trendless. A0 is few-shot generation with no fine-tuning and supplies both starting values; A1 to A9 are fine-tuned cycles. The dashed line is the no-augmentation reference.}
    \label{fig:cycles}
\end{figure}

Figure~\ref{fig:cycles} tracks the loop across its ten cycles. The per-cycle mean is flat, drifting between 0.805 and 0.819 with no trend, and the cumulative best improves exactly once, at cycle A4, from the few-shot 0.8364 to 0.8382, then holds for the remaining five cycles. 

Two explanations fit the flat mean and this data cannot separate them. The space is compressed: the random-search method's schedules have a standard deviation of only 0.011, so there is little room between an average schedule and a good one for fine-tuning to exploit. The pairing signal may be weak for the same reason. The accuracy gap inside a worse-to-better pair is often smaller than the gap the same schedule shows between seeds. Some fraction of the training pairs is therefore ordered by noise and teaches the model the wrong direction. Nothing here measures how large that fraction is. 

\subsection{Ablation Study: Segment order}
\label{sec:order}

The permutation search described in Section~\ref{sec:perm} holds each source schedule's methods, strengths, and fractions fixed and changes only the sequence, giving 55 reorderings across 15 sources drawn five apiece from the top, medium, and weak accuracy tiers.

Order moves the result. Across the 55 reorderings, final accuracy runs from 0.8056 to 0.8512 with a standard deviation of 0.0084. Within a source and its own reorderings, accuracy varies by 1.9 points on average and by as much as 3.3. The nearest comparable quantity for reseeding is the spread across the three seeds of Section~\ref{sec:seeds}, which runs from 0.15 to 1.48 points. The two are not measured the same way: a range grows with the number of runs it covers, and the reordering figure spans two to six single-seed runs against the replication's three, so the comparison favors reordering by construction. Reordering appears to move a schedule further than reseeding does, but the ranges overlap and this design cannot tell the two apart. We also assign the tiers from the same single-seed accuracies the effect is measured against. Regression to the mean would therefore push weak sources up and strong ones down even if order did nothing, and we have not run the paired three-seed experiment that would rule it out. The single best schedule in the whole study is itself a reordering, at 0.8512, above anything a search method reached: mixup for the first half of each epoch, then resizemix, then a short cutout segment. That number is also the least reliable in the paper, since re-running the same schedule across three seeds averages 0.8314 and places it behind TPE at every seed (Section~\ref{sec:seeds}). It should be read as a favorable single draw of a strong schedule rather than as a reordering that beats model-based search.

\begin{table}[tb]
    \centering
    \small
    \begin{tabular}{l c c c}
        \toprule
        \textbf{Source tier} & \textbf{Sources} & \textbf{Beats original} & \boldmath$\Delta$ \textbf{(pts)} \\
        \midrule
        Top     & 5  & 2  & $-0.7$ \\
        Medium  & 5  & 4  & $+1.5$ \\
        Weak    & 5  & 5  & $+2.1$ \\
        All     & 15 & 11 & $+1.0$ \\
        \bottomrule
    \end{tabular}
    \caption{Reordering appears to help weak schedules and hurt strong ones: it gained 2.1 points on average across the weak tier, with individual gains from 0.8 to 2.9, and lost 0.7 points on average across the top tier. Tiers are assigned from the same single-seed accuracies the effect is measured against, so some of this pattern is regression to the mean. Sources are the five highest-accuracy schedules in each accuracy tier, all with at least two segments. ``Beats original'' counts sources whose best reordering exceeds the original order; $\Delta$ is the mean over sources of (best reordering $-$ original) in accuracy points. The tiers are not matched on the number of orders tried: three of the five top-tier sources have two segments and so one alternative each, against one of five in the weak tier, so the weak tier carries more best-of-five selection than the top tier does.}
    \label{tab:tier}
\end{table}

Whether a reordering beats its original is harder to answer than whether order matters, and depends first on how many segments the schedule has. For the ten sources with three or four segments, where the generator tried five orders each, the best of those five beat the original in all ten, by 0.4 to 2.9 points. For the five two-segment sources, where the only alternative is the swap, that swap won once and lost four times, by 0.5 to 2.1 points. Part of the three- and four-segment gain is therefore selection rather than ordering, since taking the best of five tries beats a single fixed order even with no ordering effect at all. The two-segment rows, with one alternative each, are the clean per-pair test, and they mostly regress.

\begin{figure}[tb]
    \centering
    \includegraphics[width=1.0\linewidth]{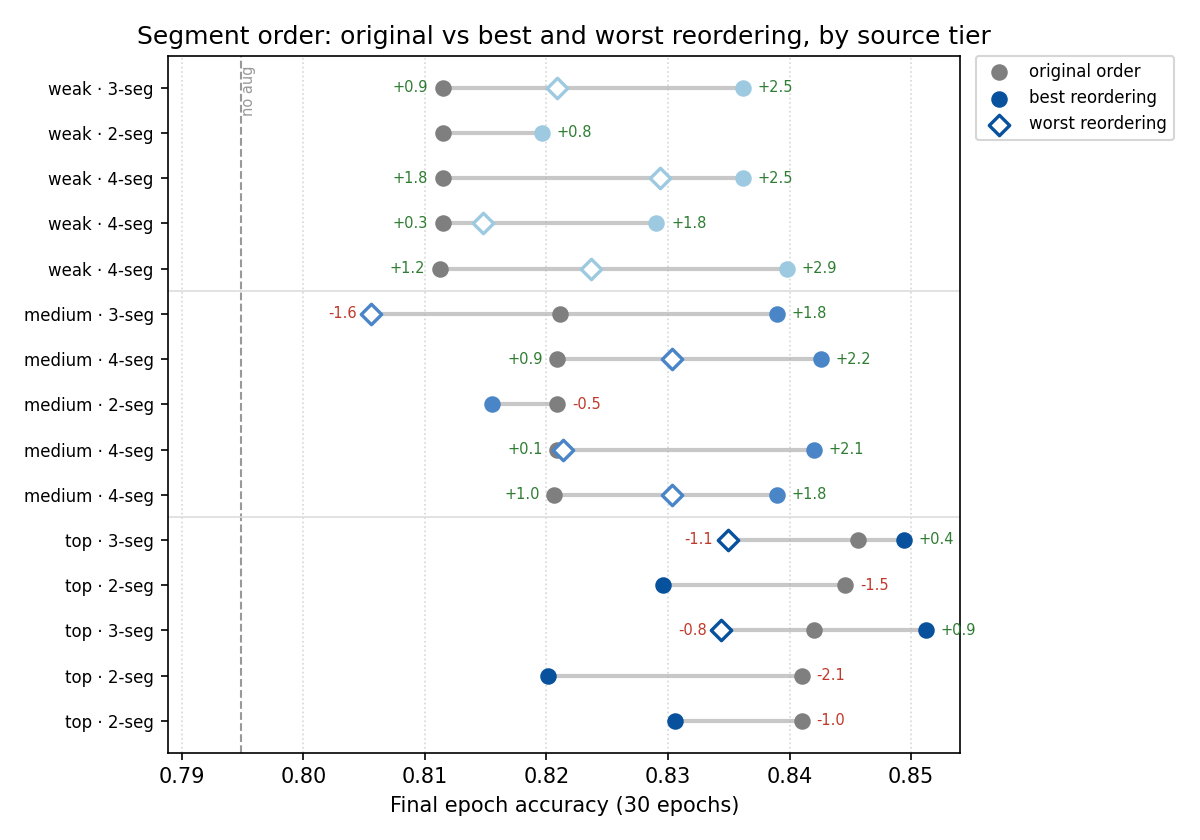}
    \caption{Segment order for all 15 source schedules, grouped by accuracy tier. Each row is one source: the grey dot is its original order, the filled dot its best reordering and the open diamond its worst, with each marked by its difference from the original in accuracy points.}
    \label{fig:order}
\end{figure}

The gain also shrinks as the source improves (Table~\ref{tab:tier}, Figure~\ref{fig:order}). Reordering the weak-tier sources gained 2.1 points on average and helped all five. The medium tier gained 1.5 and helped four of five. The top tier lost 0.7 on average and helped only two of five. One reading is that a top schedule already sits near the ceiling this space allows, leaving a new order little to add. A second is pure regression to the mean: a source is assigned to the top tier partly because its single run came out high, so its reorderings have further to fall than to rise, and the reverse holds in the weak tier. This ablation cannot separate the two, because tiers and effects come from the same measurements. The largest single gain, 2.9 points, comes from a weak four-segment source; the largest loss, 2.1 points, from swapping the two segments of a top-tier schedule.

Order appears to be a real variable. This also bounds what the single-method comparison in Section~\ref{sec:single} leaves open. Composing methods instead of running one buys about 1.8 points. Arranging a schedule is therefore not obviously a refinement applied on top of choosing its methods; on these single-seed measurements the two effects are of comparable size. A better order is not free to find. And because these measurements are single-seed and, for the multi-segment sources, a best-of-five selection, the direction of these effects is more trustworthy than their exact sizes.

\subsection{Multi-seed Replications}
\label{sec:single}
\label{sec:seeds}

To check how much of the ranking survives, we retrained the best schedule from each search method, the order ablation's winner, the no-augmentation baseline, and the two strongest single-method policies on a 90\,\% split and evaluated them on the test set at seeds 23, 42, and 59 (Table~\ref{tab:seeds}).

\begin{table}[tb]
    \centering
    \small
    \begin{tabular}{l c c c c}
        \toprule
        \textbf{Method (best schedule)} & \textbf{Single seed} & \textbf{3-seed mean} & \textbf{sd} & \textbf{95\,\% CI} \\
        \midrule
        No augmentation            & 0.7949 & 0.7890 & 0.0076 & [0.770, 0.808] \\
        \textit{CutMix alone}      & 0.8252 & 0.8096 & 0.0036 & [0.801, 0.818] \\
        \textit{ResizeMix alone}   & 0.8285 & 0.8166 & 0.0047 & [0.805, 0.828] \\
        Random search              & 0.8318 & 0.8200 & 0.0081 & [0.800, 0.840] \\
        LLM, fine-tuned            & 0.8382 & 0.8312 & 0.0008 & [0.829, 0.833] \\
        Order permutation          & 0.8512 & 0.8314 & 0.0017 & [0.827, 0.836] \\
        LLM, few-shot              & 0.8364 & 0.8317 & 0.0026 & [0.825, 0.838] \\
        TPE                        & 0.8456 & \textbf{0.8344} & 0.0011 & [0.832, 0.837] \\
        \bottomrule
    \end{tabular}
    \caption{TPE stays first under replication, the two single-method policies fall below every searched schedule on the three-seed mean, though ResizeMix alone beats random search at one of the three seeds, and no pair of search arms separates at three seeds. Rows are ordered by three-seed mean. Best schedule of each arm, the no-augmentation reference, the two strongest single-method policies (cutmix at $\alpha=2.0$ and resizemix at $\alpha=0.2$, each run for the whole epoch), and the ablation's winning reordering, re-evaluated at seeds 23, 42, and 59. ``Single seed'' is the value reported earlier, scored under the first protocol on the full training data; the mean, standard deviation, and interval (Student's $t$, two-sided, $df = 2$) are over the re-evaluation.}
    \label{tab:seeds}
\end{table}

Every searched schedule beats no augmentation at all three seeds, on average by 3.10 to 4.54 points.

The two single-method policies land between the baseline and every searched schedule. CutMix alone reaches 0.8096 and ResizeMix alone 0.8166, which is 2.06 and 2.76 points above the no-augmentation reference and, respectively, 2.48 and 1.78 points below TPE's composed schedule. Both also fall below the weakest searched arm, random search at 0.8200. Both single-method policies are themselves label-mixing methods, which is consistent with the pattern, though two policies cannot establish it.

The ranking among the search methods is a weaker claim. TPE posts the highest accuracy at each of the three seeds, yet its mean of 0.8344 sits only just above few-shot generation's 0.8317, the permutation winner's 0.8314, and the fine-tuned generator's 0.8312. At three seeds the 95\,\% intervals overlap for every pair of search arms, so TPE's lead over them is a consistent order rather than a separation these runs can verify. They do separate TPE and both LLM arms from the no-augmentation reference, and TPE and the fine-tuned generator from ResizeMix alone. Random search is last among the searched arms both before and after, and no augmentation is last overall. Between those ends the order changes: the permutation winner falls from first to third, TPE rises from second to first, and few-shot generation rises from fourth to second, passing the fine-tuned generator. Three of those finalists end up indistinguishable, the permutation winner at 0.8314, few-shot at 0.8317 and the fine-tuned generator at 0.8312 spanning 0.05 points, which is two images of 3925. TPE sits 0.30 points above that group's mean, and 0.27 above its nearest member, on intervals that still overlap. Few-shot prompting leads at two of the three seeds on a little over half the candidate budget, but the gap between the two LLM arms is 0.05 points, two images of 3925, against a seed-to-seed spread several times larger, so the swap is within noise and not evidence against the loop on its own.

Every schedule scored 0.5 to 2.0 points lower under the second protocol, partly because these runs train on 10\,\% less data. The largest drop, 1.98 points, belongs to the permutation winner, whose 0.8512 was the most heavily selected number in the study, which is consistent with a selection effect. The rest do not order cleanly: the no-augmentation reference, a single unselected run that no test-set reuse could inflate, drops 0.59 points, while few-shot generation drops less at 0.47 and random search, selected from the largest pool of all, drops 1.18. The baseline's own drop carries a standard error of about 0.44 points over three seeds, which is the same size as most of the differences between these drops, so selection and noise cannot be separated here.

\section{Limitations}
\label{sec:limits}

Each search arm was run once. The rank tests of Section~\ref{sec:ranks} compare the trials of one random run, one TPE run and one LLM loop, and those trials are not independent draws from the algorithm: a surrogate's later proposals depend on its earlier ones. What the tests describe is therefore the four runs we have, not the four methods, and a second TPE sampler seed could place its best schedule well below 0.8456. Separating the methods would need three to five repeats of each search under different sampler seeds, which costs a further corpus rather than a further analysis. The replication of Section~\ref{sec:seeds} does not fill that gap, because it retrains the winners and so measures training noise rather than search noise.

The corpus covers one dataset, one architecture, and mostly one seed per configuration.
Three seeds per finalist establish an ordering but not a separation: every pair of search methods in Table~\ref{tab:seeds} has overlapping intervals, so TPE leading at all three seeds shows a consistent ranking and not a measured gap. Settling which one is actually best needs more seeds per finalist, which is far cheaper than re-labeling the corpus.

The grammar repeats within every epoch, so it cannot express a curriculum across the training run. Mild augmentation early and strong augmentation late, the arrangement curriculum learning and Population Based Augmentation point at, lies outside this space by construction, and every order effect reported here is an order effect inside an epoch. 

The 30-epoch budget is far shorter than the 200-plus-epoch runs under which batch-level methods report their published gains, so the effect sizes here are compressed and whether a 30-epoch ranking predicts a 200-epoch one is untested. 

The order ablation rests on a best-of-five selection for its three- and four-segment sources, so the direction of its effects is firmer than their magnitudes. A larger permutation study, with every order evaluated for the shorter schedules and multiple seeds per order, would turn a demonstrated effect into a measured one.

The single-method comparison rests on two policies, resizemix and cutmix, because those were the only methods appearing among the five strongest single-segment schedules. The 1.8-point accuracy cost we put on composition is therefore the gap to the best single method we tested, not to the best single method that exists.

The LLM arm used one base model at one size, so the flat per-cycle mean may belong to OlympicCoder-7B under this budget rather than to performance-guided fine-tuning on schedules. 


\section{Conclusion}

Batch-level augmentation is almost always applied as a stationary policy, one method at one strength held constant for every batch of every epoch. This paper asked whether the arrangement of that augmentation, which methods apply at which strengths in which order, changes final accuracy enough to repay the cost of searching for a good arrangement. Two questions followed from it: what a schedule has to beat, since picking one good method and running it unchanged is the cheap alternative, and which search strategy recovers a good arrangement for the fewest training runs. The second was hard to address before, because the field had neither an agreed definition of a single schedule nor a pool of evaluated ones to compare algorithms on. We supplied both; the first needed only a baseline that we could not find reported.

94.6 percent of the 571 evaluated schedules beat the no-augmentation reference of 0.7949, between 92 and 97 percent within each search arm. The worst fell to 0.6548, 14.0 points below it, so bad schedules are rare here but cost more than the best one gains. We read that spread as the case for searching the space instead of guessing at it. It is only partly an argument for composing methods at all. Running the single best method across the whole epoch recovers 2.76 of the 4.54 points that separate the best searched schedule from no augmentation. The best composed schedule exceeds the best single-method policy we tested by the remaining 1.8. That margin is not composition alone: TPE's winner is the best of 100 tuned trials with continuous strengths, while the single-method policies were the best two of 45 grid labels, so strength tuning and selection depth are folded into it. Running TPE restricted to single-segment schedules for 100 trials would separate them, and we have not done that. That figure comes from 30-epoch runs, well short of the budgets under which these methods report their published gains, so the spread a longer run would show may be wider.

In this study model-based search spent a budget better than random sampling. TPE reached 0.8456 on 100 evaluations where random search reached 0.8318 on 206 and 0.8310 when cut to the same 100, and it placed first at all three seeds of the replication. Its winning schedule is the only one in Table~\ref{tab:best} whose strengths are finely resolved rather than round, so the margin may come from resolving strengths more finely than a coarse grid can. A finer grid would reach those values, but only by multiplying evaluations across every other dimension at the same time. Two things bound that claim. TPE's interval overlaps those of every other search arm at three seeds, and each arm was searched once, so what this establishes is an ordering within these runs and not a gap between the algorithms. 

The LLM arm returns no reliable evidence that fine-tuning helps, and the budget asymmetry runs the right way for reading it that way. Nine cycles of fine-tuning produced 137 evaluated schedules against few-shot prompting's 73, improved the cumulative best exactly once and by 0.18 points, left the per-cycle mean trendless, and placed below few-shot prompting in the re-evaluation at two of three seeds. 

What this work makes easier is a comparison we could not find set up elsewhere. Once a schedule is a validated, hashable, executable object, any search algorithm can propose one and two algorithms can be judged on the same labels instead of on separate experiments. We release the validator, the generators, and all 571 labeled schedules on that basis. The corpus is not a lookup table: strengths and fractions are continuous, so a newly proposed schedule will almost never coincide with one of the 571, and each label is a single seed whose replication standard deviation reaches 0.8 points. What it supports is a matched comparison on fixed labels, re-analysis of the kind in Section~\ref{sec:ranks}, and a starting pool for a surrogate. The space is awkward in a useful way, being variable-length, mixed discrete and continuous, and order-sensitive, which is the combination a plain vector encoding handles badly. It is far smaller than NAS-Bench-101 and not a substitute for one, because every label costs a full training run. The remaining need is scale: the same grammar run at longer budgets, on more datasets, and at more seeds per finalist would turn the ordering established here into the measured gaps a practitioner could actually budget against.


\bibliography{custom}

\end{document}